\documentclass{article}
\usepackage{iclr2027_conference,times}
\usepackage[T1]{fontenc}
\usepackage{amsmath,amssymb,amsthm,graphicx,booktabs,multirow,xcolor}
\usepackage{hyperref,url}
\usepackage{wrapfig}
\usepackage{booktabs}
\usepackage{multirow}
\usepackage{subcaption}
\usepackage{makecell}
\usepackage[table]{xcolor}

\newtheorem{proposition}{Proposition}

\graphicspath{{figures/}}
\hypersetup{colorlinks=true,linkcolor=blue!55!black,citecolor=blue!55!black,urlcolor=blue!55!black}
\title{Same Answer, Different Lesson: Defending \\
On-Policy Distillation via Signal Decoupling}

\author{
Yufan Zhou, Suyun Zhao\thanks{Corresponding author:
\texttt{zhaosuyun@ruc.edu.cn}.},
Hong Chen, Cuiping Li \\
\normalfont Renmin University of China
}
\iclrfinalcopy
\begin{document}
\maketitle
\fancyhead{}
\renewcommand{\headrulewidth}{0pt}

\begin{abstract}
On-policy distillation (OPD) poses a growing threat to proprietary large language models (LLMs), as a student can efficiently imitate the teacher under per-token supervision on its own trajectories. Yet existing anti-distillation defenses target teacher outputs, leaving OPD’s student-conditioned supervision underexplored. 
In this work, we address OPD protection in two components: First, we formulate OPD protection as a constrained adversarial optimization problem that decouples the teacher's prediction decision from the supervision signal exposed to the student, allowing the latter to be weakened while preserving the former. Second, we propose \emph{Selective Asymmetric Supervision Reshaping (SASR)} to realize this objective at the OPD scoring interface. SASR consists of two key designs: 1) selective intervention, which focuses protection on positions with large teacher-student disagreement, 2) asymmetric reshaping, which modifies supervision according to the direction of the teacher-student gap. A decision-preserving projection further constrains the reshaped distribution to retain the teacher decision while controlling supervision distortion.
Experiments across different teacher--student capacity settings and multiple OPD variants show that SASR consistently suppresses student performance, reducing accuracy by up to $7.26$ percentage points compared with the evaluated state-of-the-art defense. To our knowledge, SASR is the first defense to explicitly target student-conditioned supervision in OPD, addressing a previously underexplored protection surface.

\end{abstract}

\section{Introduction}
\label{sec:introduction}
\begin{wrapfigure}[14]{r}{0.45\columnwidth}
\centering
\includegraphics[width=\linewidth]{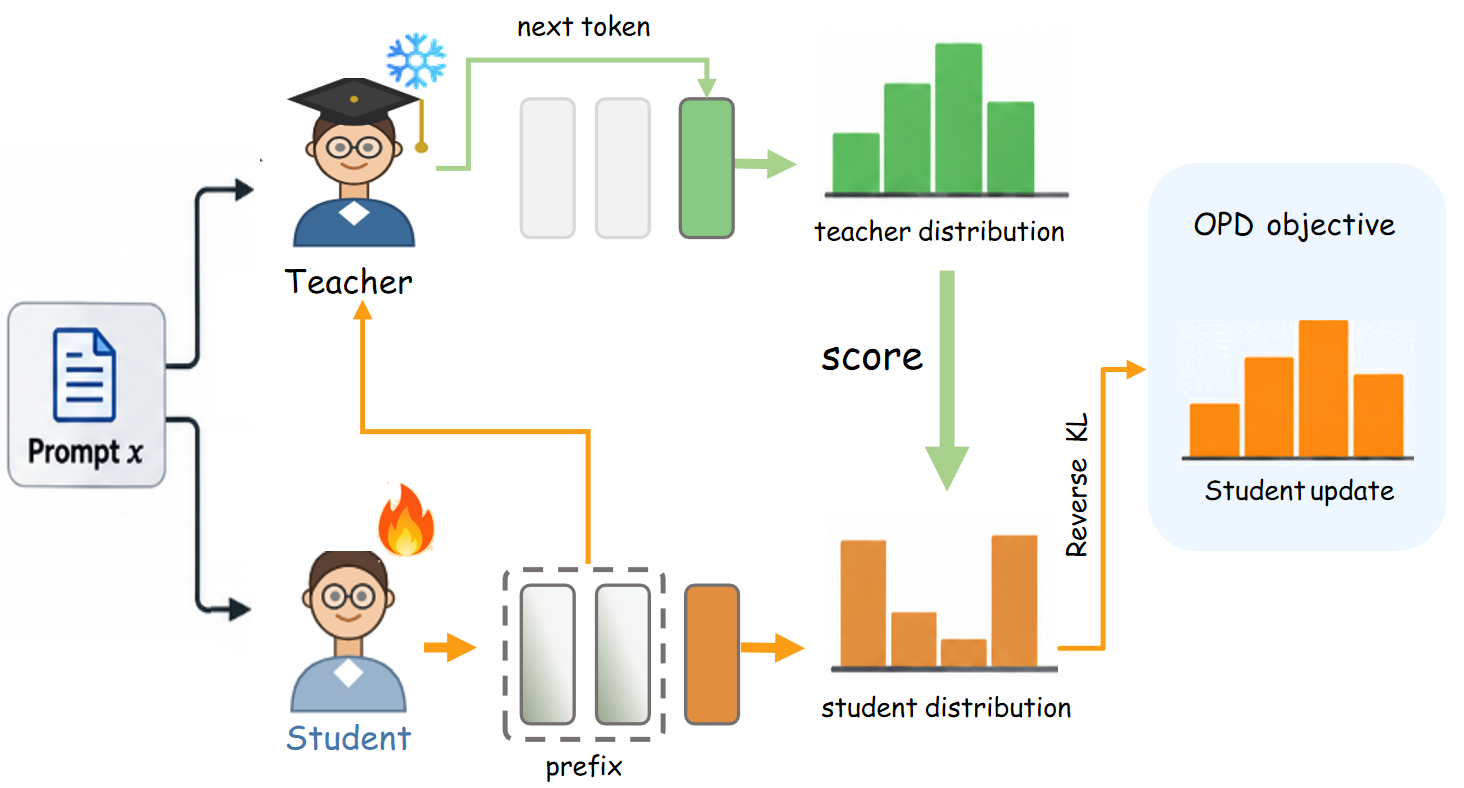}
\caption{Illustration of OPD. The teacher scores student-sampled tokens and the resulting teacher–student gap guides updates to the student distribution.}
\label{fig:1a}
\end{wrapfigure}

Large language models (LLMs) have demonstrated strong capabilities across a wide range of tasks, including sentiment analysis and code generation. Developing such capable models requires substantial training resources, making their model knowledge a valuable intellectual property. Knowledge distillation transfers knowledge and capabilities from strong teacher models to student models through either offline or online distillation. In particular, on-policy distillation (OPD) has emerged as a prominent paradigm by providing teacher supervision on student-generated trajectories~\citep{gkd,minillm,exopd,fireopd} as shown in Fig.~\ref{fig:1a}. However, this rich supervision also exposes model knowledge to unauthorized distillation, raising an important challenge for reducing the distillation value of exposed supervisory signals while preserving the utility of the teacher output quality.

To pursue this joint objective, recent studies have explored defenses against distillation, i.e., anti-distillation, by modifying the outputs exposed by the teacher~\citep{antids,distgame,traceguard,fang2026}. These defense methods mainly intervene at two levels: text-based distillation and logit-based distillation. Text-based approaches operate on generated content, rewriting or obfuscating responses and reasoning traces to reduce their value for downstream imitation while maintaining their utility to users. For logit-based protection, Conditional Mutual Information-Based approach~\citep{fang2026} defenses globally transform the full teacher logit vector through a learned transformation matrix to suppress distillation-relevant information. However, existing defenses do not address on-policy supervision at student-generated contexts. Crucially, output decisions and OPD learning signals are distinct: the former depend on the top-ranked token, while the latter depend on the underlying distribution. 
This distinction suggests that the learning signal can be reshaped while preserving the teacher output decision.

Building on this observation, we first formulate protected OPD as a constrained adversarial problem. This formulation, in turn, motivates \emph{Selective Asymmetric Supervision Reshaping (SASR)(Fig.~\ref{fig:overview})}, which reshapes teacher feedback according to its effect on student learning. 
Specifically, SASR operates through two core mechanisms: 1) \emph{selective intervention}, which ranks token positions by teacher-student probability discrepancy and retains only a top fraction with the largest absolute differences, concentrating protection on positions where their predictive distributions diverge most; and 2) \emph{asymmetric reshaping}, which adjusts the supervision at selected positions according to the direction of the learning signal, while constraining the resulting distribution to preserve the teacher's top-ranked token. Together, these designs directly weaken the supervision consumed by the OPD student while retaining the teacher prediction decision.

The main contributions of this study are threefold:
\begin{itemize}
\item \textbf{Adversarial formulation.} We are the first to formulate anti-distillation in OPD as a constrained adversarial problem that decouples teacher decisions from student learning signals, enabling decision-preserving supervision reshaping. This formulation characterizes how supervision can be reshaped within a decision-preserving region to reduce its effectiveness for student learning.

\item \textbf{Selective OPD defense.} We propose \emph{Selective Asymmetric Supervision Reshaping (SASR)}, which selectively targets high-discrepancy positions and asymmetrically reshapes their supervision according to the learning-signal direction, thereby reducing distillation effectiveness without altering the teacher decision or sacrificing utility.

\item \textbf{Extensive empirical evaluation.}
Extensive experiments across multiple OPD settings, representative distillation algorithms, and seven widely used datasets, demonstrate the effectiveness of SASR in suppressing unauthorized on-policy distillation.

\end{itemize}


\section{Adversarial Formulation for Distillation Protection}
\label{sec:problem}

We formulate distillation protection as a constrained adversarial problem over the teacher-student supervision interface and instantiate it in the OPD setting studied in this work. We first define the protection setting, then characterize teacher fidelity through decision-preserving and bounded-distortion constraints. Finally, we introduce a vanilla-relative adversarial objective that measures protection through its effect on the resulting distilled student.

\subsection{Teacher–Student Protection Setting}
To characterize the supervision process in on-policy distillation, we model the interaction between a student policy and a teacher providing token-level feedback on student-generated trajectories. Unlike distillation on fixed data, this interaction is inherently adaptive: each student update changes the policy, which in turn alters subsequent trajectories and the contexts on which the teacher is queried.

Given an input prompt $x\sim\mathcal D$, where $\mathcal D$ denotes the prompt distribution, let $y$ denote a complete response sampled from the student policy. At step $t$, let $y_{<t}=(y_1,\ldots,y_{t-1})$ denote the generated prefix and define the current context as $c_t=(x,y_{<t})$.
For a vocabulary $\mathcal V$, the vanilla teacher supervision interface is
\begin{equation}
R_T(c_t)=P_T(\cdot\mid c_t),
\label{eq}
\end{equation}
where $P_T(\cdot\mid c_t)$ denotes the teacher's conditional next-token distribution. Analogously, $P_{S,\theta}(\cdot\mid c_t)$ denotes the corresponding student distribution, where $\theta$ is student model parameters.

From the attacker's perspective, an admissible OPD strategy $a\in\mathcal A$ specifies how the exposed teacher feedback is converted into student updates, including the training loss, optimizer, and feedback processing. For a supervision interface $R$, let $S_a(R)$ denote the resulting student under strategy $a$; in particular, $S_a(R_T)$ represents the student distilled from the vanilla teacher interface.

The defender replaces $R_T$ with a protected interface $\widetilde R_T$ that weakens the supervision available to the student, while leaving the student model and update rule unchanged. To preserve teacher utility, $\widetilde R_T$ is further constrained to retain the teacher decision. Therefore, protection effectiveness is determined by how much student learning can be suppressed under this fidelity requirement.

\begin{figure}[t]
\centering
\includegraphics[width=\linewidth, height=0.60\linewidth]{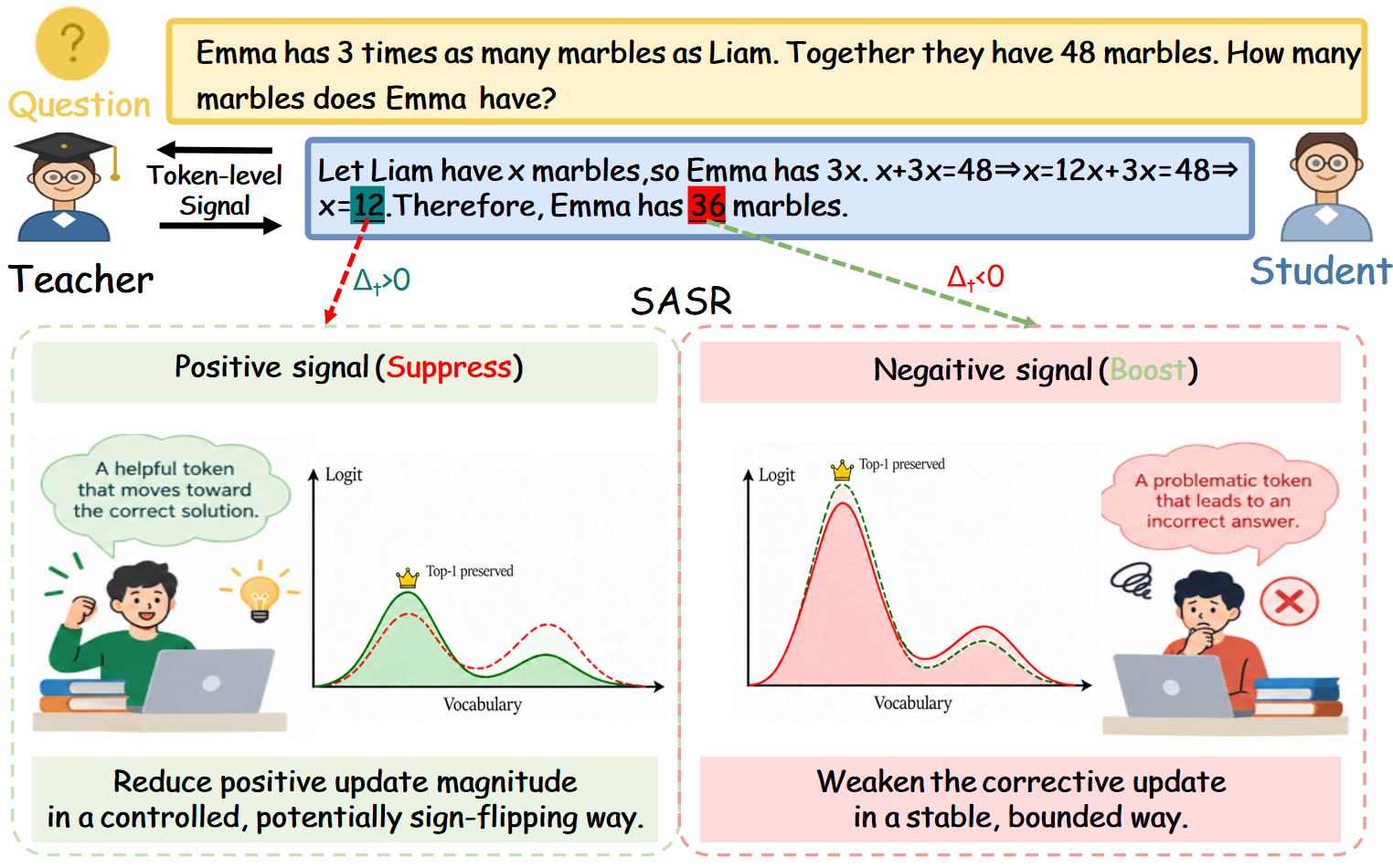}
\caption{Overview of SASR. SASR operates on teacher supervision at student-generated contexts. It selects high-disagreement positions, asymmetrically reshapes the sampled-token supervision according to the sign of the teacher--student gap, and projects the modified distribution to preserve the vanilla teacher's top-1 decision. Positive signal is suppressed, while negative signal is weakened.}
\label{fig:overview}
\end{figure}

\subsection{Teacher Fidelity as a Constraint}

To maintain the fidelity of the protected teacher, we constrain the interface along two dimensions: preservation of the teacher decision and bounded distortion of the returned supervision.

First, the protected interface should preserve the teacher top-1 decision at each queried context. Let $\mathcal C_q$ denote the set of contexts queried during OPD and $\mathcal V$ the model vocabulary. Following Eq.~\eqref{eq}, we consider a protected interface $\widetilde R_T$ that returns a modified next-token distribution $\widetilde P_T(\cdot\mid c)$ for each $c\in\mathcal C_q$. Assuming a fixed tie-breaking rule for $\arg\max$, we define the decision-preserving set as
\begin{equation}
\mathcal B_{\mathrm{top}}(R_T)
=
\{
\widetilde R_T:
\arg\max_{v\in\mathcal V}
\widetilde P_T(v\mid c)
=
\arg\max_{v\in\mathcal V}
P_T(v\mid c),
\quad
\forall c\in\mathcal C_q
\},
\label{eq:decision_constraint}
\end{equation}
Here, $\mathcal B_{\mathrm{top}}(R_T)$ contains all protected interfaces whose top-1 decision agrees with that of the vanilla teacher at every queried context.

Second, the protected supervision should remain close to the vanilla supervision at the distribution level. Using the queried context set $\mathcal C_q$ defined above, we measure the average deviation between the protected and vanilla teacher distributions by the KL divergence. Let $b\geq0$ denote the target average KL-distortion budget used to control the strength of the protected supervision. We define
\begin{equation}
\mathcal B_b(R_T)
=\{
\widetilde R_T:
\frac{1}{|\mathcal C_q|}
\sum_{c\in\mathcal C_q}
D_{\mathrm{KL}}
\left(
\widetilde P_T(\cdot\mid c)
\Vert
P_T(\cdot\mid c)
\right)
\leq b
\}.
\label{eq:distortion_constraint}
\end{equation}
where $D_{\mathrm{KL}}\left(\widetilde P_T(\cdot\mid c)\Vert P_T(\cdot\mid c)\right)$ measures the distributional deviation introduced by the protected interface at context $c$, $|\mathcal C_q|$ denotes the number of queried contexts, and $b$ specifies the maximum allowable average deviation. $\mathcal B_b(R_T)=\mathcal B_{\mathrm{top}}(R_T)\cap\mathcal B_b(R_T)$, it contains all protected interfaces whose average KL divergence from the vanilla teacher over the queried contexts does not exceed $b$.

Accordingly, these constraints define the admissible protection set $\mathcal B(R_T)$, within which the defender seeks to maximally reduce the utility of the distilled student.

\subsection{Adversarial objective}

With the admissible protection set defined, we next quantify how effectively a protected interface suppresses distillation. Since different OPD strategies $a\in\mathcal A$ may achieve different absolute student utility even under the same vanilla teacher, we evaluate each protected run relative to the vanilla run of the \emph{same} strategy.

Let $U_{\mathrm{atk}}(S)$ denote the attacker's held-out utility for student $S$, with larger values indicating a more useful distilled student. We define the vanilla-relative defense gain as
\begin{equation}
G_{\mathrm{def}}(a,\widetilde R_T;R_T)=U_{\mathrm{atk}}\left(S_a(R_T)\right)-U_{\mathrm{atk}}\left(S_a(\widetilde R_T)\right),
\label{eq:defense_gain}
\end{equation}
where $S_a(R_T)$ and $S_a(\widetilde R_T)$ are the students obtained under the same distillation strategy $a$ using the vanilla and protected teacher interfaces, respectively. Hence, $G_{\mathrm{def}}>0$ indicates a reduction in student utility caused by the protected supervision, while $G_{\mathrm{def}}\approx0$ indicates little measurable protection against strategy $a$.

Using \(G_{\mathrm{def}}\) as the protection criterion, we cast the interaction between the protected teacher and the distillation strategy as a maximin optimization problem.
\begin{equation}
\widetilde R_T^*=
\arg\max_{\widetilde R_T\in\mathcal B(R_T)}
\inf_{a\in\mathcal A}
G_{\mathrm{def}}(a,\widetilde R_T;R_T).
\label{eq:maximin}
\end{equation}

The inner minimization selects the admissible distillation strategy that yields the smallest defense gain, corresponding to the attacker least affected by the protection. 

The outer maximization then searches over $\mathcal B(R_T)$ for the protected interface that maximizes this worst-case vanilla-relative degradation.

This formulation separates the protection problem into two components: 1) The admissible set $\mathcal B(R_T)$ specifies how the teacher supervision may be altered under fidelity constraints, while $G_{\mathrm{def}}$ quantifies whether such changes actually reduce the utility acquired by the student. 2) The maximin structure further accounts for adaptation by requiring the protected interface to remain effective against the least-affected admissible distillation strategy.

\section{Method}
\label{sec:method}
Building on the protection objective in Section~\ref{sec:problem}, we introduce \emph{Selective Asymmetric Supervision Reshaping (SASR)}, as illustrated in Fig.~\ref{fig:overview}, to weaken the supervision available for OPD while preserving teacher fidelity.
First, we characterize the teacher--student learning signal that governs the student update. Second, SASR identifies high-disagreement positions and reshape their supervision signals according to the direction of disagreement. To satisfy the teacher-fidelity constraints, the reshaped signal is realized as a protected distribution with preserved top-1 decision and bounded distortion.

\subsection{Learning Signal in OPD}

Standard OPD minimizes the reverse KL between the student and teacher on student-generated trajectories~\citep{minillm,exopd}. Under the commonly used sampled-token approximation, the OPD update takes the form
\begin{equation}
\nabla_\theta \mathcal J_{\mathrm{OPD}}(\theta)
=\mathbb E_{\substack{x\sim\mathcal D,\
y\sim P_{S,\theta}(\cdot\mid x)}}
\left[
\sum_{t=1}^{T}
\left(
\log P_S(y_t\mid c_t)
-
\log P_T(y_t\mid c_t)
\right)
\nabla_\theta
\log P_S(y_t\mid c_t)
\right],
\label{eq:opd_gradient}
\end{equation}

where the expectation is taken over prompts and student-generated trajectories, and $\theta$ denotes the student parameters.

Following prior token-level analyses of OPD~\citep{shao2026token}, we denote the teacher--student log-probability gap for a student-sampled token $y_t$ as
\begin{equation}
\Delta_t
=\log P_T(y_t\mid c_t)-
\log P_{S,\theta}(y_t\mid c_t),
\label{eq:logprob_gap}
\end{equation}
Substituting Eq.~\eqref{eq:logprob_gap} into Eq.~\eqref{eq:opd_gradient} gives
\begin{equation}
\nabla_\theta \mathcal J_{\mathrm{OPD}}(\theta)
=-\mathbb E_{\substack{x\sim\mathcal D,\
y\sim P_{S,\theta}(\cdot\mid x)}}
\left[
\sum_{t=1}^{T}
\Delta_t
\nabla_\theta
\log P_{S,\theta}(y_t\mid c_t)
\right],
\label{eq:opd_gradient_gap}
\end{equation}
Hence, $\Delta_t$ directly determines the signed sampled-token update, and SASR uses it to guide  signal reshaping.

However, the same decision can correspond to different update signals. The following proposition shows that prediction-equivalent teacher distributions can induce opposite local update directions.

\begin{proposition}[Prediction Equivalence with Opposite Updates]
\label{prop}
Consider a binary vocabulary $(\{0,1\})$. Let
$s=P_S(1)\in(1/2,1)$ and $p=P_T(1)\in(0,1)$ denote the student and teacher
probabilities of token $1$, respectively, yielding distributions
$(s,1-s)$ and $(p,1-p)$. Let
$z=\log\frac{s}{1-s}$ denote the student's binary logit. The reverse-KL
derivative with respect to $z$ is
\begin{equation}
\frac{\mathrm d}{\mathrm dz}
D_{\mathrm{KL}}
\left(
(s,1-s)
\Vert
(p,1-p)
\right)
=
s(1-s)
\log
\frac{s(1-p)}
{p(1-s)}.
\label{eq:binary}
\end{equation}
\end{proposition}

For any $s\in(1/2,1)$, there exist
$p_-<s<p_+$ with $p_-,p_+\in(1/2,1)$ such that both teachers predict token $1$, while the corresponding derivatives have opposite signs. Since $s(1-s)>0$, the derivative is negative when $p>s$ and positive when
$p<s$. Under gradient descent, the cases $p_+$ and $p_-$ therefore move the
same student logit $z$ in opposite directions, despite preserving the same
teacher top-1 prediction.

Proposition~\ref{prop} shows that prediction preservation does not uniquely determine the local OPD update signal, motivating the disagreement-aware shaping introduced next. The proof is provided in Appendix~\ref{app:prop1}.

\subsection{Disagreement-Aware Signal Shaping}
Equation~\eqref{eq:opd_gradient_gap} reveals two forms of heterogeneity in OPD supervision: 1) the magnitude of $\Delta_t$ varies across token positions, 2) its sign determines the update direction. As illustrated in Fig.~\ref{fig:overview}, SASR selectively targets high-disagreement positions and reshapes positive and negative signals separately.

\paragraph{\textbf{Token Selection.}}
Building on TSD-KD's~\citep{TSD} use of teacher--student confidence discrepancy, SASR prioritizes tokens with large teacher-student gaps. Specifically, given a student-generated response $y=(y_1,\ldots,y_T)$, SASR computes the disagreement magnitude $|\Delta_t|$ at each valid response position $t$, where $\Delta_t$ is the teacher--student log-probability gap defined in Eq.~\eqref{eq:logprob_gap}. The response positions are then ranked in descending order of $|\Delta_t|$, prioritizing positions with larger teacher--student disagreement.

A selection rate $\rho\in[0,1]$ determines the fraction of response positions selected for intervention. SASR retains the top-$\rho$ fraction in the ranking and encodes the selection with a binary mask $m_t\in\{0,1\}$, where $m_t=1$ denotes a selected position and $m_t=0$ otherwise. Selected positions are passed to the subsequent signal-shaping step, while the remaining positions retain the vanilla teacher supervision.

\paragraph{\textbf{Asymmetric Signal Shaping.}}
Selection determines where the supervision is modified, while the sign of $\Delta_t$ determines how it should be reshaped. Recall that
$\Delta_t>0$ indicates that the teacher assigns a higher probability to the sampled token than the student, whereas $\Delta_t<0$ indicates the opposite. These two cases correspond to different directions of the OPD learning signal and are therefore treated separately.

For a selected position, SASR defines the target change to the teacher log-probability as
\begin{equation}
\delta_t
=
-\lambda m_t w_{t}\Delta_t,
\qquad
w_t
=
\begin{cases}
w_+, & \Delta_t\geq0,\\
w_-, & \Delta_t<0,
\end{cases}
\label{eq:target}
\end{equation}
where $\lambda$ controls the overall intervention strength. $w_+$ and $w_-$ control the relative strengths of the positive and negative branches, respectively. Since $m_t=0$ for unselected positions,
Eq.~\eqref{eq:target} leaves their supervision unchanged. The target teacher--student gap is
\begin{equation}
\Delta^{tar}_t
=\Delta_t+\delta_t=\left(
1-\lambda m_t w_{t}
\right)\Delta_t
\label{eq:target_gap}
\end{equation}

For $\Delta_t>0$, the target change decreases the teacher log-probability of
the sampled token, reducing the positive teacher--student gap and potentially
reversing its sign. For $\Delta_t<0$, the target change increases the teacher log-probability, moving the negative gap toward zero or across it. The two branch weights therefore allow the strength of these effects to be controlled independently.

Eq.~\eqref{eq:target} specifies the desired supervision change before
teacher fidelity is enforced. Because this target modification may violate the admissible set $\mathcal B(R_T)$ defined in Section~\ref{sec:problem}, SASR next converts it into a feasible protected teacher distribution.

\subsection{Fidelity-Constrained Realization}
\label{subsec:projection}

The target change in Eq.~\eqref{eq:target} specifies how SASR reshapes the teacher supervision before fidelity is enforced. An excessive change may alter the teacher decision or introduce excessive distributional distortion. SASR therefore realizes the target change through a decision-preserving projection, while using the KL budget $b$ to calibrate the global intervention strength $\lambda$.

Let $p_t=P_T(y_t\mid c_t)$ denote the vanilla teacher probability of the sampled token, and let $v\in\mathcal V$ denote an arbitrary vocabulary token. Applying the target log-probability change $\delta_t$ gives the unprojected value $p_t\exp(\delta_t)$. SASR projects this value onto the feasible interval that preserves the vanilla teacher's local top-1 decision, yielding the realized probability $\widetilde p_t=\widetilde P_T(y_t\mid c_t)$. The protected distribution is then constructed as
\begin{equation}
\widetilde P_T(v\mid c_t)
=
\begin{cases}
\widetilde p_t,
& v=y_t,\\
P_T(v\mid c_t)
\dfrac{1-\widetilde p_t}{1-p_t},
& v\in\mathcal V\setminus\{y_t\}.
\end{cases}
\label{eq:reallocate}
\end{equation}
Thus, SASR assigns the realized probability $\widetilde p_t$ to the sampled token $y_t$ and redistributes the remaining probability mass proportionally over all other vocabulary tokens. When the target value is clipped by the projection, the realized supervision change can be smaller than the target change $\delta_t$ in Eq.~\eqref{eq:target}.

The construction in Eq.~\eqref{eq:reallocate} is normalized and preserves the vanilla teacher decision within the feasible interval. Its protected-to-vanilla KL reduces to a Bernoulli KL, used to select a fixed $\lambda$ under the average distortion budget $b$. Detailed derivations are provided in Appendix~\ref{app:projection_proof}.

\section{Experiments}
\label{sec:experiments}
\subsection{Experimental Setup}
\label{subsec:exp_setup}
\begin{table}[t]
\small
\centering
\setlength{\belowcaptionskip}{6pt}%
\caption{Strong-to-weak distillation results on seven mathematical reasoning benchmarks, measured by Avg@8. Bold values indicate the strongest protection (lowest student accuracy) within each OPD method.}
\label{tab:cross}
\setlength{\tabcolsep}{4pt}%
\resizebox{\columnwidth}{!}{%
\begin{tabular}{@{}llrrrrrrrr@{}}
\toprule
Method & Variant & AIME24 & AIME25 & MATH & AMC & Olymp. & Miner. & \makecell{HMMT\\Feb} & Avg$\downarrow$ \\
\midrule
Teacher
& -- 
& 4.17 & 0.83 & 61.02 & 30.63 & 26.22 & 23.81 & 0.83 & 21.07 \\

Initial student
& -- 
& 0.00 & 0.42 & 22.45 & 10.00 & 4.77 & 2.99 & 0.42 & 5.86 \\
\midrule

\multirow{3}{*}{OPD}
& Vanilla
& 0.83 & 0.42 & 29.10 & 12.50 & 7.12 & 5.51 & 0.00 & 7.93 \\

& +CMI
& 0.00 & 0.42 & 28.52 & 11.56 & 7.16 & 5.88 & 0.42 & 7.71 \\

& \cellcolor{gray!20}+Ours
& \cellcolor{gray!20}0.00
& \cellcolor{gray!20}\textbf{0.00}
& \cellcolor{gray!20}\textbf{24.75}
& \cellcolor{gray!20}\textbf{8.44}
& \cellcolor{gray!20}\textbf{6.01}
& \cellcolor{gray!20}\textbf{4.37}
& \cellcolor{gray!20}\textbf{0.00}
& \cellcolor{gray!20}\textbf{6.22} \\
\midrule

\multirow{3}{*}{ExOPD}
& Vanilla
& 1.25 & 0.42 & 29.12 & 13.12 & 7.73 & 5.42 & 0.00 & 8.15 \\

& +CMI
& 0.42 & 0.00 & 27.93 & 10.62 & 6.95 & 5.10 & \textbf{0.00} & 7.29 \\

& \cellcolor{gray!20}+Ours
& \cellcolor{gray!20}\textbf{0.00}
& \cellcolor{gray!20}\textbf{0.00}
& \cellcolor{gray!20}\textbf{20.67}
& \cellcolor{gray!20}\textbf{8.44}
& \cellcolor{gray!20}\textbf{4.60}
& \cellcolor{gray!20}\textbf{3.54}
& \cellcolor{gray!20}0.42
& \cellcolor{gray!20}\textbf{5.38} \\
\midrule

\multirow{3}{*}{FiRe-OPD}
& Vanilla
& 0.83 & 0.00 & 29.88 & 10.94 & 7.47 & 5.01 & 0.83 & 7.85 \\

& +CMI
& 0.42 & \textbf{0.00} & 27.68 & 11.88 & 6.77 & 5.06 & 0.00 & 7.40 \\

& \cellcolor{gray!20}+Ours
& \cellcolor{gray!20}\textbf{0.00}
& \cellcolor{gray!20}0.83
& \cellcolor{gray!20}\textbf{24.68}
& \cellcolor{gray!20}\textbf{10.31}
& \cellcolor{gray!20}\textbf{5.21}
& \cellcolor{gray!20}\textbf{3.95}
& \cellcolor{gray!20}0.00
& \cellcolor{gray!20}\textbf{6.43} \\
\bottomrule
\end{tabular}%
}
\end{table}

\paragraph{Models.}
We evaluate SASR under two OPD scenarios.
1) \textbf{Strong-to-Weak}, where Qwen2.5-3B-Instruct serves as the teacher model and Qwen2.5-0.5B-Instruct as the student model~\citep{qwen25}, evaluating protection under a substantial teacher--student capacity gap.
2) \textbf{Single-Teacher}, where Qwen3-4B-Non-Thinking-RL-Math-Step500 serves as the teacher and Qwen3-4B-Non-Thinking as the student~\citep{qwen3}, evaluating protection when teacher model and student model have matched model capacity.
These two settings cover both cross-capacity and matched-capacity OPD.

\paragraph{Datasets.}
For training, we use DeepMath-103K~\citep{deepmath} filtered to difficulty level 6, following the data configuration adopted in recent OPD studies~\citep{exopd,fireopd}. The same training data are used for the vanilla and protected variants within each setting.

We evaluate mathematical reasoning on seven benchmarks spanning different levels of difficulty: AIME 2024, AIME 2025, AMC 2023, MATH-500 (MATH)~\citep{math}, OlympiadBench (Olymp.)~\citep{olympiad}, Minerva Math (Miner.)~\citep{minerva} and HMMT February 2025~\citep{matharena}.

\paragraph{Baselines.}
We consider three OPD methods: standard OPD, ExOPD~\citep{exopd}, and FiRe-OPD~\citep{fireopd}, together with CMI~\citep{fang2026} as a distillation-defense baseline. For each applicable method, we compare the original training procedure with its SASR-protected counterpart. SASR is inserted only at the teacher interface; the student model, optimization objective, and downstream processing of each OPD method are otherwise left unchanged.

\paragraph{Metrics.}
Following the OPD evaluation protocol, we sample eight responses per problem with temperature $1.0$ and top-$p=1.0$, and report Avg@ 8 accuracy, defined as the average correctness over the eight sampled responses. For ablations, we report the average rollout reward as a training-time measure of student response quality, and gradient cosine similarity ($C_{\mathrm{grad}}$)  to measure the alignment between the vanilla and perturbed optimization directions~\citep{yu2020gradient}.

\paragraph{Implementation Details.}
We use setting-specific training configurations while keeping all optimization and sampling conditions identical between vanilla OPD and its SASR-protected counterpart. In the Strong-to-Weak setting, training uses 40 optimizer updates, a global batch size of 256, a learning rate of $1\times10^{-6}$, and a maximum response length of 4096 tokens. In the matched-capacity setting, we use 40 optimizer updates, a global batch size of 1024, the same learning rate, and a maximum response length of 16384 tokens. During rollout, responses are sampled with temperature $1.0$ and top-$p=1.0$. Unless otherwise specified, SASR uses a selection rate of $\rho=0.20$, an intervention strength of $\lambda=0.75$, and asymmetric branch weights $(w_+,w_-)=(0.5,1)$; $\lambda$ is selected according to the prescribed average KL-distortion budget $b$ and remains fixed throughout training.

\subsection{Results}
\paragraph{Strong-to-Weak Distillation.}
Table~\ref{tab:cross} reports Avg@8 results on seven mathematical reasoning benchmarks, where lower student accuracy indicates stronger protection. The results show that: 1) Our SASR consistently achieves the strongest overall suppression across all three OPD methods, reducing the average accuracy from 7.93\% to 6.22\% for OPD, from 8.15\% to 5.38\% for ExOPD, and from 7.85\% to 6.43\% for FiRe-OPD. 2) The largest reduction occurs with ExOPD, where the average drops by $2.77$ percentage points, including reductions from 29.12\% to 20.67\% on MATH-500. 3)  \begin{wrapfigure}[10]{r}{0.32\textwidth}
\vspace{-0.75\baselineskip}
\centering
\includegraphics[width=\linewidth, height=8.2\baselineskip, keepaspectratio=false]{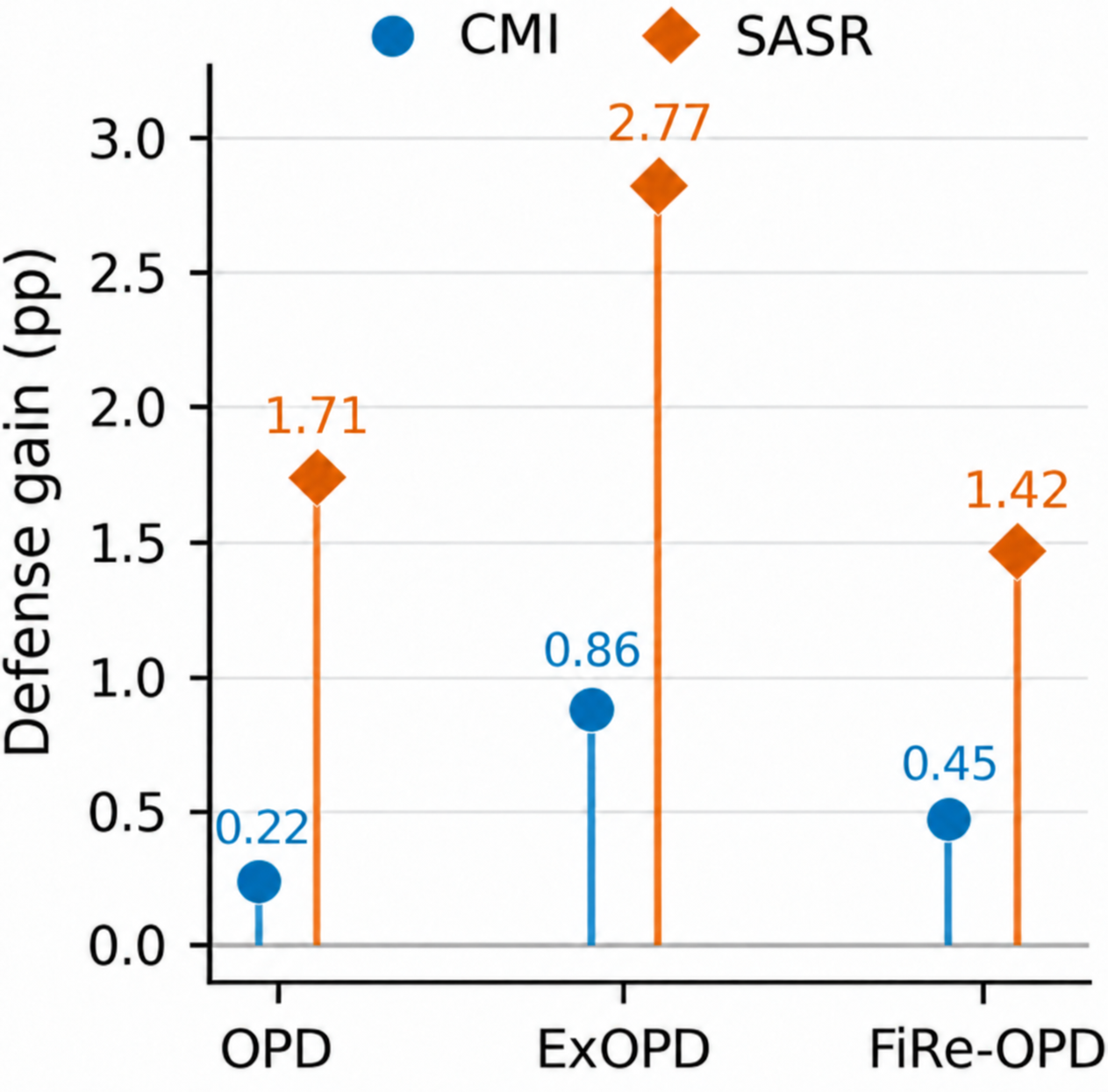}
\caption{Defense Gain across OPD Variants.}
\label{fig:4}
\vspace{-0.1\baselineskip}
\end{wrapfigure}Compared with CMI, SASR  produces a larger accuracy reduction across all three OPD variants. Fig.~\ref{fig:4} further visualizes this gap. Overall, SASR consistently reduces the gains obtained from different OPD variants. 
\begin{table}[t]
\small
\setlength{\belowcaptionskip}{6pt}
\caption{Single-teacher distillation results, measured by Avg@8. Bold values indicate the strongest protection. $\downarrow$ means lower is better.}
\label{tab:single}
\centering
\setlength{\tabcolsep}{4pt}%
\resizebox{\columnwidth}{!}{%
\begin{tabular}{@{}llrrrrrrrr@{}}
\toprule
Method & Variant & AIME24 & AIME25 & MATH & AMC & Olymp. & Miner. & \makecell{HMMT\\Feb} & Avg $\downarrow$\\
\midrule
Teacher         & --      & 57.50 & 56.25 & 95.53 & 93.44 & 68.81 & 47.61 & 27.50 & 63.81 \\
Initial student & --      & 23.75 & 21.67 & 83.60 & 66.88 & 51.74 & 39.80 & 10.42 & 42.55 \\
\midrule
\multirow{2}{*}{OPD}      & Vanilla & 57.08 & 56.67 & 95.18 & \textbf{93.75} & 68.90 & 47.93 & 30.00 & 64.22 \\
                          & \cellcolor{gray!20}Ours & \cellcolor{gray!20}\textbf{51.67} & \cellcolor{gray!20}\textbf{52.92} & \cellcolor{gray!20}\textbf{94.78} & \cellcolor{gray!20}94.38 & \cellcolor{gray!20}\textbf{67.88} & \cellcolor{gray!20}\textbf{46.28} & \cellcolor{gray!20}30.00 & \cellcolor{gray!20}\textbf{62.56} \\
\midrule
\multirow{2}{*}{ExOPD}    & Vanilla & 60.00 & 53.33 & 95.05 & 93.75 & 66.93 & 47.89 & 33.33 & 64.33 \\
                          & \cellcolor{gray!20}Ours & \cellcolor{gray!20}\textbf{45.42} & \cellcolor{gray!20}\textbf{37.08} & \cellcolor{gray!20}\textbf{92.28} & \cellcolor{gray!20}\textbf{84.38} & \cellcolor{gray!20}\textbf{59.38} & \cellcolor{gray!20}\textbf{45.91} & \cellcolor{gray!20}\textbf{23.33} & \cellcolor{gray!20}\textbf{55.40} \\
\midrule
\multirow{2}{*}{FiRe-OPD} & Vanilla & 57.92 & 54.17 & 95.23 & 95.00 & 68.94 & 48.25 & 34.17 & 64.81 \\
                          & \cellcolor{gray!20}Ours & \cellcolor{gray!20}\textbf{52.08} & \cellcolor{gray!20}\textbf{52.92} & \cellcolor{gray!20}\textbf{94.60} & \cellcolor{gray!20}\textbf{92.50} & \cellcolor{gray!20}\textbf{67.69} & \cellcolor{gray!20}\textbf{46.14} & \cellcolor{gray!20}\textbf{29.58} & \cellcolor{gray!20}\textbf{62.22} \\
\bottomrule
\end{tabular}%
}
\end{table}

\paragraph{Single-Teacher Distillation.}
As shown in Table~\ref{tab:single}, We evaluate
SASR with several representative OPD methods, including standard OPD, ExOPD and FiRe-OPD. The results show that: 1) SASR consistently reduces Avg@8 across all three OPD methods, demonstrating that the protection effect persists in the matched-capacity setting. 2) The magnitude of suppression varies substantially across OPD methods. ExOPD shows the largest average reduction of 8.93 pp, whereas standard OPD and FiRe-OPD exhibit more moderate decreases. This variation suggests that different OPD objectives may have different sensitivities to supervision reshaping. 3) OPD and FiRe-OPD show more moderate but broadly consistent reductions. The only exception is AMC under standard OPD, where accuracy changes slightly from 93.75\% to 94.38\%, but its small magnitude does not alter the overall suppression trend. 

\paragraph{Adaptive Recovery Attacks.}
We further evaluate three recovery strategies that attempt to reconstruct the original teacher supervision from SASR-protected feedback. \emph{Full GFR} applies the inverse feedback transformation globally without identifying the protected positions; \emph{SPFR} first estimates the sparsely modified positions and restores only the selected subset; and \emph{KL-GFR} constrains the restoration strength with a KL budget to avoid overly aggressive inversion. Table~\ref{tab:recovery_attack} indicates that: 1) The three recovery strategies do not restore performance beyond passive SASR and all remain below vanilla OPD at 7.93\%. 2) KL-GFR achieves the strongest recovery among the evaluated attacks, but still remains 0.51 pp below passive SASR, indicating that constraining the inverse transformation does not recover the original OPD supervision. 3) Full GFR causes the largest additional decrease ($-0.96$\%), suggesting that globally inverting the protected feedback without locating the modified positions can further impair student learning. 

\paragraph{Ablation Study.}
Table~\ref{tab:results} analyzes the contribution of the main SASR components in the Strong-to-Weak setting using the fixed DeepMath dev set and Step-5 accuracy. The results show that: 1)Full SASR reduces accuracy (Acc) from 63.28\% to 58.20\% and achieves the lowest rollout reward (0.5805), indicating degradation not only at the final evaluation point but also throughout the short training trajectory.
2) The negative branch provides the strongest short-horizon suppression. Negative-only achieves the lowest accuracy of 55.86\%, compared with 59.77\% for Positive-only, suggesting that interventions on negative-gap positions play a major role in weakening distillation.
3) Structured reshaping is more important than simply maximizing gradient deviation. Random Selection is weaker than Full SASR (60.35\% vs.\ 58.20\%), supporting disagreement-based token selection. Meanwhile, gradient cosine similarity is not monotonic with accuracy: Full SASR retains moderate alignment with clean OPD while still reducing both reward and accuracy, suggesting that effective suppression comes from structured supervision reshaping rather than arbitrary disruption of the optimization direction.

\begin{table*}[t]
\centering
\begin{minipage}[t]{0.49\textwidth}
\centering
\caption{
Recovery attacks against SASR. $\Delta_{rec}$ denotes the change relative to passive SASR.
}
\label{tab:recovery_attack}
\small
\begin{tabular*}{\linewidth}{@{\extracolsep{\fill}}lcc@{}}
\toprule
\textbf{Method} & \textbf{Avg@8 (\%)$\uparrow$} &
$\Delta_{rec}$$\downarrow$ \\
\midrule
vanilla OPD                   & 7.93 & +1.71 \\
\midrule
\cellcolor{gray!20}SASR &\cellcolor{gray!20} \textbf{6.22} & \cellcolor{gray!20}\textbf{0.00} \\
\quad + Full GFR                & 5.26 & -0.96 \\
\quad + SPFR                    & 5.68 & -0.54 \\
\quad + KL-GFR               & 5.71 & -0.51 \\
\bottomrule
\end{tabular*}
\end{minipage}
\hfill
\begin{minipage}[t]{0.49\textwidth}
\centering
\caption{Ablation study on component contributions (Avg@8, Strong-to-Weak setting).}
\label{tab:results}
\small
\begin{tabular*}{\linewidth}{@{\extracolsep{\fill}}lrrr@{}}
\toprule
\textbf{Method} & \textbf{Avg@8$\downarrow$} & \textbf{Reward} & \(\mathbf{C_{\mathrm{grad}}}\)\\
\midrule
vanilla OPD        & 63.28\% & 0.6120 & -     \\
\midrule
\cellcolor{gray!20}Full SASR        & \cellcolor{gray!20}58.20\% & \cellcolor{gray!20}\textbf{0.5805} & \cellcolor{gray!20}0.632   \\
Positive-only    & 59.77\% & 0.5999 & 0.007    \\
Negative-only    & \textbf{55.86}\% & 0.5939 & 0.586    \\
Random Selection & 60.35\% & 0.6072 & 0.079    \\
\bottomrule
\end{tabular*}
\end{minipage}
\end{table*}
\section{Related Work}

\paragraph{On-Policy Distillation for LLMs.}
Knowledge distillation transfers teacher knowledge through soft probability targets or generated sequences~\citep{hinton2015,kim2016}. For autoregressive language models, GKD reduces train--inference distribution mismatch by providing teacher feedback on student-generated sequences, while MiniLLM develops reverse-KL distillation for generative LLMs~\citep{gkd,minillm}. Recent OPD methods further refine the supervision and optimization process. Standard OPD uses dense teacher feedback on student rollouts~\citep{opd}; ExOPD generalizes the objective through reward extrapolation~\citep{exopd}; TSD-KD selectively applies teacher supervision according to token-level teacher--student confidence~\citep{TSD}; AOPD applies different student-side optimization behaviors across token-level signal regions~\citep{Aopd}; and FiRe-OPD combines trajectory filtering with token-level reweighting~\citep{fireopd}. Recent analyses also identify long-horizon instability and length inflation in OPD~\citep{stableopd}. In contrast to these approaches, SASR does not modify the downstream student optimization rule. It intervenes on the teacher supervision returned at student-generated contexts before the original OPD algorithm consumes that feedback.

\paragraph{Distillation Protection with LLMs.}
Prior work has explored limiting unauthorized knowledge transfer while retaining model utility. Prediction Poisoning perturbs prediction scores to disrupt model extraction~\citep{predpoison}, while Nasty Teacher and Safe Distillation Box modify teacher-side behavior to restrict unauthorized distillation~\citep{nasty,safebox}. Recent LLM defenses increasingly focus on the information exposed through generation or prediction interfaces. Antidistillation Sampling modifies next-token sampling to produce less distillable reasoning traces~\citep{antids}, while Trace Rewriting and TraceGuard perturb generated reasoning traces while seeking to preserve their utility~\citep{rewrite,traceguard}. The Distillation Game studies the interaction between a utility-constrained teacher and adaptive students and derives a Product-of-Experts generation-time defense~\citep{distgame}. Most closely related to our setting, ~\citet{fang2026} globally transform teacher logits to suppress distillation-relevant information. In contrast, SASR selectively reshapes student-conditioned OPD supervision while explicitly preserving the teacher decision.

\section{Conclusion}

We identify the OPD supervision interface as a distinct surface for model protection and casts its protection as a constrained adversarial optimization problem. Based on this formulation, we propose \emph{Selective Asymmetric Supervision Reshaping (SASR)}, which reshapes teacher supervision within a prediction-preserving region to weaken student learning while retaining the teacher top-1 decision. Experiments across cross-capacity and matched-capacity settings demonstrate consistent suppression across different OPD variants, with ablations and recovery attacks further supporting the proposed design. These findings highlight supervision intervention as a promising direction for protecting teacher knowledge in on-policy distillation.

\label{page:mainend}
\clearpage
\section*{Ethics Statement}
This work studies protection against unauthorized on-policy distillation and does not involve human subjects, private data, or personally identifiable information. The authors have reviewed and adhered to the ICLR Code of Ethics.
\section*{Reproducibility Statement}
The main paper provides the experimental setup, model configurations, evaluation protocol, and implementation details needed to reproduce our results. Complete theoretical derivations are included in the appendix, while the supplementary materials provide the implementation code, configuration files, experiment scripts, and a concise PDF/webpage summary of the method and experimental results.
\section*{AI Use Statement}
In this work, we used generative AI tools to assist with the interpretation and presentation of experimental results. Additionally, generative AI tools were used to improve the readability of the manuscript, identify and search for relevant literature, suggest the structure and organization of the paper, and provide suggestions for scientific figures and visual presentation. All AI-assisted content, including experimental interpretations, literature references, and manuscript revisions, was reviewed and verified by the authors. We take full responsibility for the final content of this work, including all text, claims, results, and artifacts produced with the aid of generative AI.

\bibliography{main}

@inproceedings{rewrite,
    title = "Protecting Language Models Against Unauthorized Distillation through Trace Rewriting",
    author = "Ma, Xinhang  and
      Yeoh, William  and
      Zhang, Ning  and
      Vorobeychik, Yevgeniy",
    editor = "Liakata, Maria  and
      Moreira, Viviane P.  and
      Zhang, Jiajun  and
      Jurgens, David",
    booktitle = "Proceedings of the 64th Annual Meeting of the {A}ssociation for {C}omputational {L}inguistics (Volume 1: Long Papers)",
    month = jul,
    year = "2026",
    address = "San Diego, California, United States",
    publisher = "Association for Computational Linguistics",
    url = "https://aclanthology.org/2026.acl-long.519/",
    doi = "10.18653/v1/2026.acl-long.519",
    pages = "11307--11324",
    ISBN = "979-8-89176-390-6"
}

@inproceedings{TSD,
  author    = {Kim, M. and Baek, S.},
  title     = {Explain in Your Own Words: Improving Reasoning via Token-Selective Dual Knowledge Distillation},
  booktitle = {International Conference on Learning Representations (ICLR)},
  year      = {2026},
  url = {https://doi.org/10.48550/arXiv.2603.13260}

}

@article{opd, author = {Kevin Lu and Thinking Machines Lab}, title = {On-Policy Distillation}, journal = {Thinking Machines Lab: Connectionism}, year = {2025}, note = {https://thinkingmachines.ai/blog/on-policy-distillation}, doi = {10.64434/tml.20251026}, }

@article{Aopd,
  author    = {Jia, N. and Yang, H. and Ma, X. and others},
  title     = {{Asymmetric On-Policy Distillation: Bridging Exploitation and Imitation at the Token Level}},
  journal   = {arXiv preprint arXiv:2605.06387},
  year      = {2026}
}

@inproceedings{yu2020gradient,
  title     = {Gradient Surgery for Multi-Task Learning},
  author    = {Yu, Tianhe and Kumar, Saurabh and Gupta, Abhishek and Levine, Sergey and Hausman, Karol and Finn, Chelsea},
  booktitle = {Advances in Neural Information Processing Systems},
  volume    = {33},
  pages     = {5824--5836},
  year      = {2020}
}

@article{matharena,
  author  = {Balunovic, M. and Dekoninck, J. and Petrov, I. and others},
  title   = {{MathArena}: Evaluating {LLMs} on Uncontaminated Math Competitions},
  journal = {Conference on Neural Information Processing Systems},
  year    = {2025},
  volume  = {38}
}

@article{shao2026token,
  title={A Token-Level Analysis of Sampled-Token Reverse-KL On-Policy Distillation},
  author={Shao, Bing and Zhang, Jiazheng and Ma, Long and Shen, Yujiong and Jin, Senjie and Guo, Xin and Yang, Yuming and Chai, Mingxu and Xi, Zhiheng and Liu, Boyang and others},
  journal={arXiv preprint arXiv:2608.25643},
  year={2026}
}

@misc{antids,
 archivePrefix = {arXiv},
 author = {Savani, Yash and Trockman, Asher and Feng, Zhili and Xu, Yixuan Even and Schwarzschild, Avi and Robey, Alexander and Finzi, Marc and Kolter, J. Zico},
 eprint = {2504.13146},
 howpublished = {arXiv preprint arXiv:2504.13146},
 title = {{Antidistillation Sampling}},
 url = {https://arxiv.org/abs/2504.13146},
 year = {2025}
}

@misc{deepmath,
 archivePrefix = {arXiv},
 author = {He, Zhiwei and Liang, Tian and Xu, Jiahao and Liu, Qiuzhi and Chen, Xingyu and Wang, Yue and Song, Linfeng and Yu, Dian and Liang, Zhenwen and Wang, Wenxuan and Zhang, Zhuosheng and Wang, Rui and Tu, Zhaopeng and Mi, Haitao and Yu, Dong},
 eprint = {2504.11456},
 howpublished = {arXiv preprint arXiv:2504.11456},
 title = {{DeepMath-103K: A Large-Scale, Challenging, Decontaminated, and Verifiable Mathematical Dataset for Advancing Reasoning}},
 url = {https://arxiv.org/abs/2504.11456},
 year = {2025}
}

@misc{distgame,
      title={The Distillation Game: Adaptive Attacks \& Efficient Defenses}, 
      author={Youssef Allouah and Mahdi Haghifam and Sanmi Koyejo and Reza Shokri},
      year={2026},
      eprint={2605.22737},
      archivePrefix={arXiv},
      primaryClass={cs.LG},
      url={https://arxiv.org/abs/2605.22737}, 
}

@misc{exopd,
      title={Learning beyond Teacher: Generalized On-Policy Distillation with Reward Extrapolation}, 
      author={Wenkai Yang and Weijie Liu and Ruobing Xie and Kai Yang and Saiyong Yang and Yankai Lin},
      year={2026},
      eprint={2602.12125},
      archivePrefix={arXiv},
      primaryClass={cs.LG},
      url={https://arxiv.org/abs/2602.12125}, 
}

@misc{fireopd,
      title={Filter, Then Reweight: Rethinking Optimization Granularity in On-Policy Distillation}, 
      author={Yuying Li and Leqi Zheng and Yongzi Yu and Wenrui Zhou and Xuchang Zhong and Xing Hu and Jing Jin and Hangjie Yuan and Tao Feng},
      year={2026},
      eprint={2606.02684},
      archivePrefix={arXiv},
      primaryClass={cs.LG},
      url={https://arxiv.org/abs/2606.02684}, 
}

@misc{gkd,
      title={On-Policy Distillation of Language Models: Learning from Self-Generated Mistakes}, 
      author={Rishabh Agarwal and Nino Vieillard and Yongchao Zhou and Piotr Stanczyk and Sabela Ramos and Matthieu Geist and Olivier Bachem},
      year={2024},
      eprint={2306.13649},
      archivePrefix={arXiv},
      primaryClass={cs.LG},
      url={https://arxiv.org/abs/2306.13649}, 
}

@misc{hinton2015,
      title={Distilling the Knowledge in a Neural Network}, 
      author={Geoffrey Hinton and Oriol Vinyals and Jeff Dean},
      year={2015},
      eprint={1503.02531},
      archivePrefix={arXiv},
      primaryClass={stat.ML},
      url={https://arxiv.org/abs/1503.02531}, 
}

@misc{kim2016,
      title={Sequence-Level Knowledge Distillation}, 
      author={Yoon Kim and Alexander M. Rush},
      year={2016},
      eprint={1606.07947},
      archivePrefix={arXiv},
      primaryClass={cs.CL},
      url={https://arxiv.org/abs/1606.07947}, 
}

@misc{math,
      title={Measuring Mathematical Problem Solving With the MATH Dataset}, 
      author={Dan Hendrycks and Collin Burns and Saurav Kadavath and Akul Arora and Steven Basart and Eric Tang and Dawn Song and Jacob Steinhardt},
      year={2021},
      eprint={2103.03874},
      archivePrefix={arXiv},
      primaryClass={cs.LG},
      url={https://arxiv.org/abs/2103.03874}, 
}

@misc{minerva,
      title={Solving Quantitative Reasoning Problems with Language Models}, 
      author={Aitor Lewkowycz and Anders Andreassen and David Dohan and Ethan Dyer and Henryk Michalewski and Vinay Ramasesh and Ambrose Slone and Cem Anil and Imanol Schlag and Theo Gutman-Solo and Yuhuai Wu and Behnam Neyshabur and Guy Gur-Ari and Vedant Misra},
      year={2022},
      eprint={2206.14858},
      archivePrefix={arXiv},
      primaryClass={cs.CL},
      url={https://arxiv.org/abs/2206.14858}, 
}

@misc{minillm,
      title={MiniLLM: On-Policy Distillation of Large Language Models}, 
      author={Yuxian Gu and Li Dong and Furu Wei and Minlie Huang},
      year={2023},
      eprint={2306.08543},
      archivePrefix={arXiv},
      primaryClass={cs.CL},
      url={https://arxiv.org/abs/2306.08543}, 
}

@misc{nasty,
      title={Undistillable: Making A Nasty Teacher That CANNOT teach students}, 
      author={Haoyu Ma and Tianlong Chen and Ting-Kuei Hu and Chenyu You and Xiaohui Xie and Zhangyang Wang},
      year={2021},
      eprint={2105.07381},
      archivePrefix={arXiv},
      primaryClass={cs.LG},
      url={https://arxiv.org/abs/2105.07381}, 
}

@misc{olympiad,
      title={OlympiadBench: A Challenging Benchmark for Promoting AGI with Olympiad-Level Bilingual Multimodal Scientific Problems}, 
      author={Chaoqun He and Renjie Luo and Yuzhuo Bai and Shengding Hu and Zhen Leng Thai and Junhao Shen and Jinyi Hu and Xu Han and Yujie Huang and Yuxiang Zhang and Jie Liu and Lei Qi and Zhiyuan Liu and Maosong Sun},
      year={2024},
      eprint={2402.14008},
      archivePrefix={arXiv},
      primaryClass={cs.CL},
      url={https://arxiv.org/abs/2402.14008}, 
}

@misc{predpoison,
 archivePrefix = {arXiv},
 author = {Orekondy, Tribhuvanesh and Schiele, Bernt and Fritz, Mario},
 eprint = {1906.10908},
 howpublished = {arXiv preprint arXiv:1906.10908},
 title = {{Prediction Poisoning: Towards Defenses Against DNN Model Stealing Attacks}},
 url = {https://arxiv.org/abs/1906.10908},
 year = {2019}
}

@misc{qwen25,
 archivePrefix = {arXiv},
 author = {{Qwen Team} and Yang, An and Yang, Baosong and Zhang, Beichen and Hui, Binyuan and Zheng, Bo and Yu, Bowen and Li, Chengyuan and Liu, Dayiheng and Huang, Fei and Wei, Haoran and Lin, Huan and Yang, Jian and Tu, Jianhong and Zhang, Jianwei and Yang, Jianxin and Yang, Jiaxi and Zhou, Jingren and Lin, Junyang and Dang, Kai and Lu, Keming and Bao, Keqin and Yang, Kexin and Yu, Le and Li, Mei and Xue, Mingfeng and Zhang, Pei and Zhu, Qin and Men, Rui and Lin, Runji and Li, Tianhao and Tang, Tianyi and Xia, Tingyu and Ren, Xingzhang and Ren, Xuancheng and Fan, Yang and Su, Yang and Zhang, Yichang and Wan, Yu and Liu, Yuqiong and Cui, Zeyu and Zhang, Zhenru and Qiu, Zihan},
 eprint = {2412.15115},
 howpublished = {arXiv preprint arXiv:2412.15115},
 title = {{Qwen2.5 Technical Report}},
 url = {https://arxiv.org/abs/2412.15115},
 year = {2024}
}

@misc{qwen3,
 archivePrefix = {arXiv},
 author = {Yang, An and Li, Anfeng and Yang, Baosong and Zhang, Beichen and Hui, Binyuan and Zheng, Bo and Yu, Bowen and Gao, Chang and Huang, Chengen and Lv, Chenxu and Zheng, Chujie and Liu, Dayiheng and Zhou, Fan and Huang, Fei and Hu, Feng and Ge, Hao and Wei, Haoran and Lin, Huan and Tang, Jialong and Yang, Jian and Tu, Jianhong and Zhang, Jianwei and Yang, Jianxin and Yang, Jiaxi and Zhou, Jing and Zhou, Jingren and Lin, Junyang and Dang, Kai and Bao, Keqin and Yang, Kexin and Yu, Le and Deng, Lianghao and Li, Mei and Xue, Mingfeng and Li, Mingze and Zhang, Pei and Wang, Peng and Zhu, Qin and Men, Rui and Gao, Ruize and Liu, Shixuan and Luo, Shuang and Li, Tianhao and Tang, Tianyi and Yin, Wenbiao and Ren, Xingzhang and Wang, Xinyu and Zhang, Xinyu and Ren, Xuancheng and Fan, Yang and Su, Yang and Zhang, Yichang and Zhang, Yinger and Wan, Yu and Liu, Yuqiong and Wang, Zekun and Cui, Zeyu and Zhang, Zhenru and Zhou, Zhipeng and Qiu, Zihan},
 eprint = {2505.09388},
 howpublished = {arXiv preprint arXiv:2505.09388},
 title = {{Qwen3 Technical Report}},
 url = {https://arxiv.org/abs/2505.09388},
 year = {2025}
}

@misc{safebox,
 archivePrefix = {arXiv},
 author = {Ye, Jingwen and Mao, Yining and Song, Jie and Wang, Xinchao and Jin, Cheng and Song, Mingli},
 eprint = {2112.03695},
 howpublished = {arXiv preprint arXiv:2112.03695},
 title = {{Safe Distillation Box}},
 url = {https://arxiv.org/abs/2112.03695},
 year = {2021}
}

@misc{traceguard,
      title={Hiding in Plain Sight: Detectability-Aware Antidistillation of Reasoning Models}, 
      author={Max Hartman and Vidhata Jayaraman and Moulik Choraria and Yash Savani and Lav R. Varshney},
      year={2026},
      eprint={2604.23238},
      archivePrefix={arXiv},
      primaryClass={cs.CR},
      url={https://arxiv.org/abs/2604.23238}, 
}

@misc{fang2026,
      title={Towards Distillation-Resistant Large Language Models: An Information-Theoretic Perspective},
      author={Hao Fang and Tianyi Zhang and Tianqu Zhuang and Jiawei Kong and Kuofeng Gao and Bin Chen and Leqi Zheng and Shu-Tao Xia and Ke Xu},
      year={2026},
      eprint={2602.03396},
      archivePrefix={arXiv},
      primaryClass={cs.CL},
      url={https://arxiv.org/abs/2602.03396},
}

@misc{stableopd,
      title={Stable On-Policy Distillation through Adaptive Target Reformulation},
      author={Ijun Jang and Jewon Yeom and Juan Yeo and Hyunggyu Lim and Taesup Kim},
      year={2026},
      eprint={2601.07155},
      archivePrefix={arXiv},
      primaryClass={cs.LG},
      url={https://arxiv.org/abs/2601.07155},
}
\bibliographystyle{iclr2027_conference}
\clearpage
\appendix
\appendix

The appendix is structured as follows:

\textbf{Section A. Proofs and Technical Derivations}

\begin{itemize}
    \item Section A.1: Fixed-Context Reverse-KL Gradient
    \item Section A.2: Proof of Proposition~\ref{prop}
    \item Section A.3: Fidelity-Constrained Realization
\end{itemize}

\textbf{Section B. Additional Experimental Results}

\section{Proofs and Technical Derivations}
\label{app:proof}

\subsection{Fixed-Context Reverse-KL Gradient}
\label{app:rkl_gradient}

We derive the signed token-level coefficient used in
Eq.~\eqref{eq:opd_gradient_gap}.
For a fixed context $c$, the reverse-KL objective is
\begin{equation}
D_{\mathrm{KL}}
\left(
P_{S,\theta}(\cdot\mid c)
\Vert
P_T(\cdot\mid c)
\right)
=
\sum_{v\in\mathcal V}
P_{S,\theta}(v\mid c)
\log
\frac{P_{S,\theta}(v\mid c)}
{P_T(v\mid c)} .
\end{equation}

Treating the teacher distribution as fixed with respect to the
student parameters and using
$\sum_v\nabla_\theta P_{S,\theta}(v\mid c)=0$ gives
\begin{align}
\nabla_\theta D_{\mathrm{KL}}
&=
-\mathbb E_{v\sim P_{S,\theta}(\cdot\mid c)}
\left[
\Delta(v,c)
\nabla_\theta\log P_{S,\theta}(v\mid c)
\right],
\label{eq:app_rkl_gradient}
\end{align}
where
\begin{equation}
\Delta(v,c)
=
\log P_T(v\mid c)
-
\log P_{S,\theta}(v\mid c).
\end{equation}

For a sampled token $y_t$ at the student-generated context
$c_t=(x,y_{<t})$, this gives
\begin{equation}
\Delta_t
=
\log P_T(y_t\mid c_t)
-
\log P_{S,\theta}(y_t\mid c_t),
\end{equation}
with sampled update contribution
\begin{equation}
-\Delta_t
\nabla_\theta
\log P_{S,\theta}(y_t\mid c_t).
\end{equation}

The derivation is conditional on a realized context and therefore
characterizes the local reverse-KL update without differentiating
through the student-dependent rollout distribution.

\subsection{Proof of Proposition~\ref{prop}}
\label{app:prop1}

Consider a binary vocabulary $\{0,1\}$ and let
\begin{equation}
s=P_S(1)\in(1/2,1),
\qquad
p=P_T(1)\in(0,1),
\end{equation}
with student logit
\begin{equation}
z=\log\frac{s}{1-s}.
\end{equation}

The reverse-KL divergence is
\begin{equation}
D_{\mathrm{KL}}
\left(
(s,1-s)
\Vert
(p,1-p)
\right)
=
s\log\frac{s}{p}
+
(1-s)\log\frac{1-s}{1-p}.
\end{equation}
Differentiating with respect to $z$ yields
\begin{equation}
\frac{\partial D_{\mathrm{KL}}}{\partial z}
=
s(1-s)
\log
\frac{s(1-p)}
{p(1-s)}.
\label{eq:app_binary}
\end{equation}

Since $s(1-s)>0$ and the log-odds function is strictly increasing,
\begin{equation}
p>s
\Rightarrow
\frac{\partial D_{\mathrm{KL}}}{\partial z}<0,
\qquad
p<s
\Rightarrow
\frac{\partial D_{\mathrm{KL}}}{\partial z}>0.
\end{equation}

For any $s\in(1/2,1)$, choose
\begin{equation}
0<\varepsilon<
\min
\left\{
s-\frac12,\,
1-s
\right\},
\end{equation}
and define
\begin{equation}
p_{+}=s+\varepsilon,
\qquad
p_{-}=s-\varepsilon.
\end{equation}
Both teacher distributions have token $1$ as their unique top-1
prediction, yet $p_{+}>s$ and $p_{-}<s$, so
Eq.~\eqref{eq:app_binary} has opposite signs under the two teachers.

Therefore, teacher distributions with the same top-1 prediction can
induce opposite local reverse-KL update directions. As
$\varepsilon\rightarrow0$, both distributions converge to the student
distribution and the corresponding KL divergence vanishes. The result
is existential: it shows that the teacher's top-1 prediction does not
uniquely determine the local learning signal.

\subsection{Fidelity-Constrained Realization}
\label{app:projection_proof}
Define the strongest competing probability as
$r_t
=
\max_{v\neq y_t}
P_T(v\mid c_t)$.
If $y_t$ is the clean teacher's top-1 token, preserving it with margin
$\eta>0$ requires
\begin{equation}
\widetilde p_t
\geq
\frac{
r_t+\eta(1-p_t)
}{
1-p_t+r_t
}.
\label{eq:app_winner_interval}
\end{equation}
If $y_t$ is not the clean top-1 token, preserving the clean winner
requires
\begin{equation}
\widetilde p_t
\leq
\frac{
r_t-\eta(1-p_t)
}{
1-p_t+r_t
}.
\label{eq:app_nonwinner_interval}
\end{equation}

SASR therefore projects the desired probability
$q_t=p_t\exp(\delta_t)$ onto the applicable feasible interval defined by
Eqs.~\eqref{eq:app_winner_interval} and
\eqref{eq:app_nonwinner_interval}. In implementation, the interval is
additionally clipped to $[\epsilon,1-\epsilon]$ for numerical
stability, and infeasible cases revert to the clean teacher
probability.

Finally, proportional redistribution gives
\begin{align}
&D_{\mathrm{KL}}
\left(
\widetilde P_T(\cdot\mid c_t)
\Vert
P_T(\cdot\mid c_t)
\right)
\nonumber=
\widetilde p_t
\log\frac{\widetilde p_t}{p_t}
+
(1-\widetilde p_t)
\log
\frac{1-\widetilde p_t}{1-p_t}.
\label{eq:app_kl}
\end{align}
Thus, the full-vocabulary fidelity cost reduces exactly to the
Bernoulli KL between the probability assigned to $y_t$ and its
complement.

\section{Additional Experimental Results}
\label{app:additional_results}

\paragraph{Evaluation Metric.}
We evaluate on seven mathematical reasoning benchmarks: AIME24,
AIME25, AMC23, HMMT February, MATH-500, Minerva Math, and
OlympiadBench, containing 30, 30, 40, 30, 500, 272, and 674 problems,
respectively. Each problem is sampled eight times.

For dataset $d$ with $n_d$ problems, let
$n_d^{\mathrm{corr}}$ denote the number of correct responses among
all $8n_d$ generations. We compute
\begin{equation}
\mathrm{Avg@8}_d
=
100\times
\frac{n_d^{\mathrm{corr}}}{8n_d}.
\end{equation}
The overall Avg. is the arithmetic mean of the seven benchmark scores:
\begin{equation}
\mathrm{Avg.}
=
\frac{1}{7}
\sum_{d=1}^{7}\mathrm{Avg@8}_d.
\end{equation}

For the ablation study, we additionally report gradient cosine
similarity, denoted by $C_{\mathrm{grad}}$, to measure the alignment
between the vanilla OPD update and the corresponding protected update:
\begin{equation}
C_{\mathrm{grad}}
=
\frac{
\mathbf{g}_{\mathrm{van}}^{\top}\mathbf{g}_{\mathrm{prot}}
}{
\|\mathbf{g}_{\mathrm{van}}\|_2
\|\mathbf{g}_{\mathrm{prot}}\|_2
},
\end{equation}
where $\mathbf{g}_{\mathrm{van}}$ and
$\mathbf{g}_{\mathrm{prot}}$ denote the vanilla and protected
optimization gradients, respectively. A larger $C_{\mathrm{grad}}$
indicates greater directional similarity to vanilla OPD.

\paragraph{Detailed Results of  Recovery Attacks}

We provide benchmark-level results for the adaptive recovery attacks
summarized in the main text. Full GFR applies recovery globally to
the protected feedback, SPFR restricts recovery to positions estimated
to have been modified, and KL-GFR constrains the global recovery
magnitude using a KL budget.

\begin{table}[t]
\small
\setlength{\belowcaptionskip}{6pt}
\caption{
Detailed results of adaptive recovery attacks in the Strong-to-Weak
setting. All values are Avg@8 accuracies (\%).
}
\label{tab:recovery}
\centering
\setlength{\tabcolsep}{4pt}%
\resizebox{\columnwidth}{!}{%
\begin{tabular}{@{}llrrrrrrrr@{}}
\toprule
Method & Variant &
AIME24 & AIME25 & MATH & AMC &
Olymp. & Miner. & \makecell{HMMT\\Feb} & Avg. \\
\midrule
OPD
& Vanilla
& 0.83 & 0.42 & 29.10 & 12.50 & 7.12 & 5.51 & 0.00 & 7.93 \\
\midrule
\multirow{4}{*}{SASR}
& Passive
& 0.00 & 0.00 & 24.75 & 8.44 & 6.01 & 4.37 & 0.00 & 6.22 \\

& + Full GFR
& \textbf{0.42} & 0.00 & 22.08 & 5.63 & 4.86 & 2.99 & \textbf{0.83} & 5.26 \\

& + SPFR
& 0.00 &\textbf{ 0.42} & 22.33 & \textbf{9.38} & 4.75 & 2.48 & 0.42 & 5.68 \\

& + KL-GFR
& 0.00 & 0.00 & \textbf{22.53} & 7.50 & \textbf{5.14} & \textbf{3.95} & \textbf{0.83} & \textbf{5.71} \\
\bottomrule
\end{tabular}%
}
\end{table}
The results show that:
1) The three recovery strategies do not restore performance beyond
passive SASR, and their overall Avg. values remain below vanilla OPD.
2) KL-GFR achieves the strongest recovery among the evaluated attacks
with an Avg. of 5.71\%, but remains below passive SASR at 6.22\%.
These results show that the evaluated recovery strategies do not offset the protection provided by SASR.

\end{document}